\documentclass[letterpaper,10pt,conference]{ieeeconf}
\IEEEoverridecommandlockouts
\ifdefined\pdfminorversion
\fi

\usepackage[utf8]{inputenc}
\usepackage[T1]{fontenc}
\usepackage{mathptmx}
\usepackage{cite}
\usepackage{url}
\usepackage{booktabs,multirow}
\usepackage{amsmath,amsfonts,amssymb,mathtools}
\usepackage{graphicx}
\usepackage{microtype}
\usepackage{xcolor}
\usepackage{nicefrac}
\usepackage{algorithm,algorithmic}
\usepackage{placeins}
\usepackage{listings}
\usepackage[draft]{hyperref}
\usepackage[capitalize,noabbrev]{cleveref}
\title{\LARGE\bf Interactive Navigation for Open-Vocabulary Object Goals\\
in Cluttered Environments}
\author{%
\authorblockN{Siyuan Li, Qinqin Xiao, Jia Yu, Taiyan Lang, and Peng Liu}
\authorblockA{Harbin Institute of Technology, China}
}

\begin{document}
\maketitle
\thispagestyle{empty}
\pagestyle{empty}

\begin{abstract}
Object-goal navigation (ObjectNav) is a fundamental problem in embodied intelligence, requiring an agent to localize and reach a target object in an unknown environment. While existing ObjectNav methods show great promise in well-defined simulators, real-world environments with open-set objects and cluttered layouts, pose significant challenges in exploration for open-vocabulary goals and path reachability. To address these challenges, we propose a novel Interactive Navigation approach for Open-Vocabulary object Goals (INOVG) in cluttered environments. By mapping open-vocabulary goals to functional landmarks, INOVG presents an effective global exploration policy that alleviates the lack of reliable room-level priors for fine-grained objects. To handle obstructions in cluttered environments, INOVG selectively interacts with objects along the path to restore reachability. Experiments on RoboTHOR and HM3D-OVON demonstrate that INOVG improves open-vocabulary ObjectNav performance in standard navigation settings. Furthermore, experiments in cluttered scenarios with blocked access to the goal show that INOVG can effectively restore path reachability, underscoring the importance of context-aware interaction reasoning in cluttered environments. In addition, we deploy INOVG on a real mobile manipulation platform, and the robot successfully performs goal-driven navigation with selective object interactions, even in the presence of real-world sensing and mapping noise.
\end{abstract}

\section{Introduction}
Embodied intelligence, at the intersection of robotics and artificial intelligence, has attracted significant attention in recent years \cite{roy2021machine}.
Within the embodied intelligence domain, Object-Goal Navigation (ObjectNav) is a fundamental research problem, where an agent explores an unknown scene to reach a given object goal \cite{batra2020objectnav}.
Due to the long-horizon nature of the ObjectNav problem, existing approaches mostly adopt a hierarchical structure \cite{chaplot2020object,gervet2023navigating,ramakrishnan2022poni,zhai2023peanut}: A perception module handles the current scene and incrementally builds a top-down semantic map. In the meantime, a global policy proposes subgoals on the map to explore the object goal. Given the subgoal, a local policy outputs 
navigation actions. 
The navigation succeeds when the agent reaches the vicinity of the goal.

\begin{figure}[tb]
    \centering
    \includegraphics[width=\linewidth]{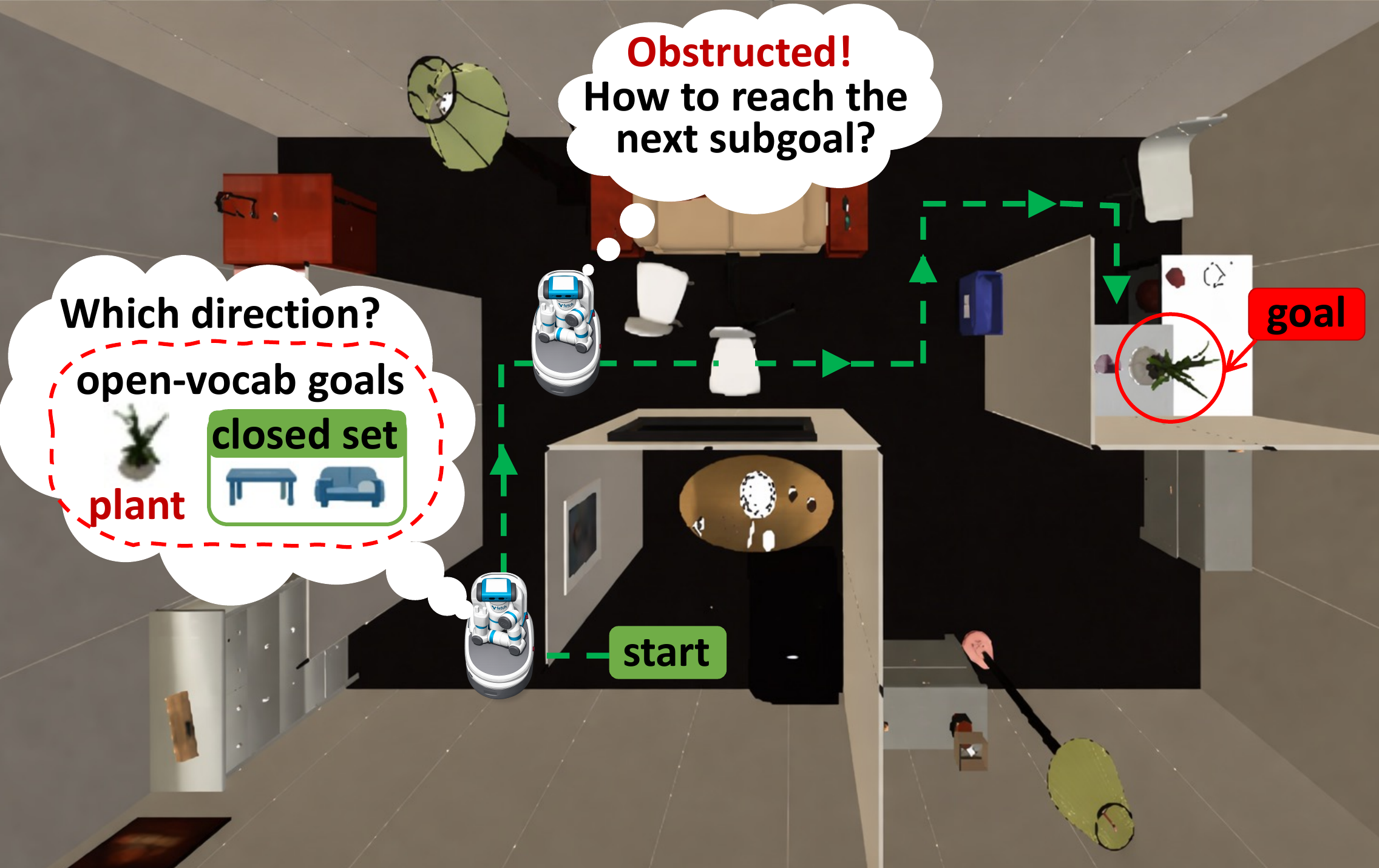}
    \caption{ObjectNav in open environments faces two challenges: (i) open-vocabulary object goals; and (ii) cluttered object layouts.}
    \label{fig:motivating}
\end{figure}

Although existing ObjectNav methods have achieved strong performance on simulated benchmarks\cite{ramakrishnan2022poni,yu2024trajectory,zhang2024imagine}, open real-world environments pose more challenges, where object categories are not restricted to a closed set, and object layouts can be densely cluttered, as shown in Figure \ref{fig:motivating}. 
First, since objects are open-ended, the goals are open-vocabulary, introducing significant challenges for the global policy. 
Second, due to cluttered object layouts, the path from the start to the goal may be obstructed, leaving no alternatives, which requires more flexible local policies.

Regarding the global policy, previous navigation approaches can be divided into two categories:
neural policies trained with reinforcement learning (RL) \cite{chaplot2020object,li2020hrl4in,wang2023curriculum}, and large-language-model (LLM) based commonsense reasoning \cite{zhou2023esc,cai2024bridging,yin2025unigoal}.
Most RL-based ObjectNav methods  are trained on %
 a predefined set of goal categories, 
and therefore often require additional grounding mechanisms to handle open-vocabulary goals.
For LLM-based methods, since LLMs are generally pretrained on Internet-scale data, their reasoning abilities enable them to successfully navigate to common furniture goals in clearly functional rooms, e.g., a bed in a bedroom. However, for fine-grained object goals with flexible positions, (e.g., the plant in Figure \ref{fig:motivating} may appear across multiple rooms, such as bedrooms or studies), solely relying on the commonsense knowledge encoded in LLMs can hardly support successful navigation, especially when the room function in the map is not clearly designed.

In terms of the local navigation policy, when encountering obstacles, most approaches either stop and fail \cite{chaplot2020object,khandelwal2022simple}, or try to traverse weak barriers \cite{schoch2024sight,zhang2024interactive}.
With advances in robotics, mobile robots are equipped with arms, and recent works attempt to interact with the obstacles to clear the path \cite{zeng2021pushing,dai2025interactive,wang2024interactive}. Specifically, existing interactive navigation methods first classify the interactive properties of the obstacles, and then use the corresponding manipulation skill to remove them. However, navigation is inherently long-horizon, and largely influenced by surroundings, so labeling a single obstacle without considering its surroundings (spatial context) can hardly be accurate. Especially for real robots, sensor noise degrades the quality of mapping. Without considering spatial context, unnecessary interactions are more likely to be triggered during navigation.

To address the open-vocabulary and cluttered-layout challenges in ObjectNav, we propose INOVG, a novel Interactive Navigation framework for Open-Vocabulary Goals. 
INOVG is structured hierarchically with two main parts: a relabel-based exploratory global policy, and a context-aware interactive local policy. 
To handle open-vocabulary goals, the global policy performs landmark-guided exploration via semantic relabeling, i.e., mapping challenging fine-grained object goals to nearby salient landmarks, such as typical household furniture. The paths to enumerable landmarks can be easily obtained through RL or LLMs.
With the subgoal specified by the global policy,
the next problem is how to reach the subgoal for a blocked path. To address this issue, INOVG introduces a context-aware interaction map, and integrates it into a fast-marching-based local policy, enabling goal-driven selective interaction and restoring path reachability in cluttered environments.

INOVG is evaluated on RoboTHOR~\cite{deitke2020robothor} and HM3D-OVON~\cite{yokoyama2024hm3d} for standard open-vocabulary ObjectNav, and on RoboTHOR for cluttered interactive navigation.
INOVG has achieved competitive performance over recent open-vocabulary ObjectNav methods in standard settings.
Under obstacle-blocked and randomly cluttered navigation settings, INOVG restores path reachability through selective interaction, improving over OVNav+ADIN \cite{wang2024interactive} by 19.0\% Success and 12.05\% SPL in the critical-path blockage setting.
Real-world deployment further demonstrates reliable goal-driven navigation with selective object interaction, even under real sensing and mapping noise.
In summary, the main contributions of this work can be listed as follows:
\begin{itemize}
    \item \textbf{Relabel-based exploratory global policy.}
As fine-grained objects cannot be exhaustively enumerated, and are beyond the knowledge of LLMs, we propose a relabeling scheme for effective exploration of fine-grained objects.
    \item \textbf{Context-aware interactive local policy.}
To handle the obstacles with minimal cost, we develop a context-aware interaction map, and integrate it into the local navigation policy equipped with manipulation skills.
\end{itemize}

\section{Related Work}

\textbf{Object-Goal Navigation.}
Object-goal navigation (ObjectNav) requires an embodied agent to find a target object category in an unseen environment~\cite{batra2020objectnav}. 
Early studies mainly assume a closed set of object categories and learn semantic exploration or navigation policies from annotated environments and demonstrations~\cite{khandelwal2022simple,chaplot2020object,ramrakhya2022habitat,ramrakhya2023pirlnav}. 
Although these methods achieve strong performance under predefined category spaces, they are difficult to directly generalize to free-form or long-tail object goals. To relax the closed-set assumption, zero-shot and open-vocabulary navigation methods exploit vision-language models, semantic maps, and foundation-model priors. 
ZSON~\cite{majumdar2022zson}, PSL~\cite{sun2024prioritized}, SSNet~\cite{zhao2022zero}, VLMaps~\cite{huang2022visual}, NLMap~\cite{chen2022open}, and PixNav~\cite{cai2024bridging} ground language goals into visual or map-based representations. 
More recent methods further improve generalization through open-vocabulary benchmarks and unified goal representations, including HM3D-OVON~\cite{yokoyama2024hm3d}, VLFM~\cite{yokoyama2024vlfm}, GOAT~\cite{chang2023goatthing}, UniGoal~\cite{yin2025unigoal}, Uni-NaVid~\cite{zhang2024uni}, MTU3D~\cite{zhu2025move}, TANGO~\cite{ziliotto2025tango}, and GAMap~\cite{yuan2024gamap}. 
Despite these advances, existing open-vocabulary ObjectNav methods can be unstable for fine-grained goals with flexible spatial distributions, while our method maps such goals to functional landmarks for more structured exploration.

\textbf{Interactive Navigation.} 
Existing methods primarily handle point-goal navigation, using learned interaction models~\cite{zeng2021pushing}, causal planning~\cite{wang2023camp}, curriculum learning~\cite{wang2023curriculum}, hierarchical reinforcement learning~\cite{li2020hrl4in}, or hybrid planning to decide when and how to push obstacles~\cite{he2024interactive}. 
Other works model long-term interaction effects with memory or scene representations~\cite{li2023transformer,sang2024learning}, or introduce traversability estimation~\cite{schoch2024sight}, LLM/VLM reasoning~\cite{zhang2024interactive}, and affordance-based interaction planning~\cite{wang2024interactive}. 
Nevertheless, these methods are mostly designed for geometric or point goals, and usually infer object interactability from isolated obstacles. 
In contrast, INOVG addresses open-vocabulary ObjectNav in cluttered scenes by jointly reasoning about goal exploration and context-aware interaction.

\section{Problem Formulation}

\label{sec:problem_definition}
This work investigates interactive navigation towards open-vocabulary object goals in unknown indoor environments.
Specifically, an agent is randomly initialized in a previously unseen environment consisting of static objects, navigable free space, and a set of movable objects, some of which may block the way to the goal.
$G$ denotes the goal object category, drawn from an open-set label space rather than a predefined closed vocabulary set.
The agent's objective is to navigate to any physical instance that belongs to the target category $G$.
To successfully reach a target, the agent needs to actively interact with movable objects in the environment to restore path accessibility.
At each timestep $t$, the agent receives an observation consisting of an egocentric RGB image $I_t$, the depth image $D_t$, and sensor pose $p_t$.
With this observation, the agent makes decisions and selects an action $a_t$ from a hybrid action space
\begin{equation}
\mathcal{A}=\mathcal{A}_{\text{nav}} \cup \mathcal{A}_{\text{int}} \cup \{\texttt{STOP}\},
\end{equation}
where $\mathcal{A}_{\text{nav}}$ denotes navigation actions for the robot's motion, and $\mathcal{A}_{\text{int}}$ denotes interactive actions for manipulating obstacles.
$\texttt{STOP}$ represents the action of terminating the navigation process.

The navigation trajectory is considered successful if the agent executes the \texttt{STOP} action within a distance threshold $d_s$ from the target object, and the target is visible in the agent's field of view without requiring further movement.
The objective of ObjectNav is to maximize the success rate for goal $G$ across diverse task scenes. 

\begin{figure*}[t]
\centering
\includegraphics[width=\textwidth]{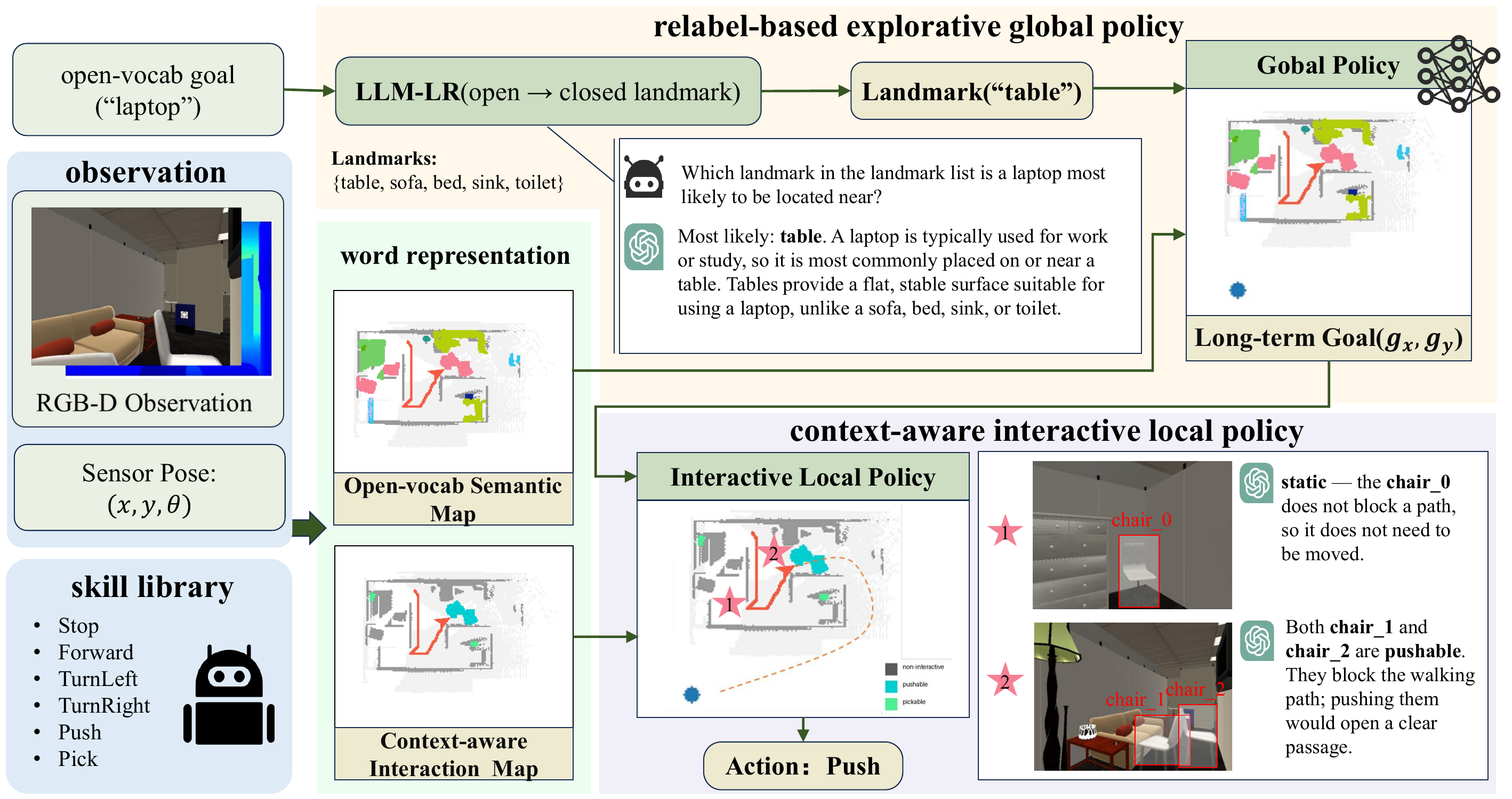}
\caption{
Overview of the INOVG framework.
Given an open-vocabulary goal and RGB-D observations, INOVG builds object-centric semantic and interaction maps.
The relabel-based global policy maps the goal to a closed-set landmark for long-term exploration.
The context-aware local policy reasons about obstacle interactability and selects navigation or manipulation actions.
Together, the two policies enable open-vocabulary ObjectNav with physical interaction in cluttered scenes.
}
\label{fig:system}
\end{figure*}

\section{Approach}
\label{sec:approach}
Figure \ref{fig:system} provides an overview of INOVG, the Interactive Navigation framework toward Open-Vocabulary object Goals. The INOVG framework first incrementally builds a world representation consisting of two maps: 
an open-vocabulary semantic map and a context-aware interaction map (Sec.~\ref{sec:world_rep}). 
With the semantic map, INOVG introduces a relabel-based exploratory global policy to generate subgoals (Sec.~\ref{sec:global_policy}).
Given the subgoals, a local policy based on the interaction map 
outputs both navigation and manipulation actions to reach the goal (Sec.~\ref{sec:interactive_pointnav}). Both maps are updated online when new observations are acquired, and the global-local loop continues until the goal is reached.

\subsection{World Representation}

\label{sec:world_rep}
\paragraph{Open-Vocabulary Semantic Map}
Let $\mathcal{M}^{\text{sem}}$ denote an open-vocabulary semantic map. 
At each timestep, a perception module composed of a VLM and Grounded-SAM (GroundingDINO \cite{liu2024grounding} with SAM \cite{kirillov2023segany}) produces a set of detected instances $\{(c_k, m_k)\}_{k=1}^{K_t}$ from observation $I_t$ as follows. 
$c_k$ is an object label and $m_k$ is a pixel-level segmentation mask.
First, a VLM is employed to detect objects from $I_t$, and the VLM 
is instructed to reuse existing labels when semantically consistent, and to introduce new labels only when necessary, yielding an open-ended but controlled label space. 
Given the resulting object list, GroundingDINO is adopted to associate textual labels with corresponding image regions, while SAM further refines these regions into pixel-accurate segmentation masks. Using the depth $D_t$ and the sensor pose $p_t$, masked pixels are projected into $\mathcal{M}^{\text{sem}}$.

\paragraph{Context-aware Interaction Map}
Semantic occupancy $\mathcal{M}^{\text{sem}}$ indicates where objects are located, but cannot determine whether objects in an occupied region should be interacted with to facilitate navigation. We therefore maintain a context-aware interaction map $\mathcal{M}^{\text{act}}$, aligned with $\mathcal{M}^{\text{sem}}$, where each occupied cell is annotated with an interaction type. For each detected object $o_k$, we infer its interaction attribute through intrinsic manipulability and context-aware interaction necessity perspectives. Intrinsic manipulability indicates whether the object can be physically manipulated under the robot embodiment constraints, e.g., small and lightweight objects are pickable, medium-sized objects are pushable, while large furniture, appliances, fixed or wall-attached objects are static. Furthermore, we introduce interaction necessity to avoid unnecessary interaction. Interaction necessity suggests whether manipulating the object is useful in the current scene, i.e., whether it blocks the route toward the current subgoal or target and whether moving it can plausibly restore traversability. The final interaction label is assigned as
\begin{equation}
att_k =
\begin{cases}
\mathsf{pick}, & m_k=\mathsf{pick} \land n_k=1, \\
\mathsf{push}, & m_k=\mathsf{push} \land n_k=1, \\
\mathsf{static}, & \text{otherwise},
\end{cases}
\end{equation}
where $m_k$ denotes the intrinsic manipulability of object $o_k$, and $n_k$ indicates whether interaction is necessary for restoring reachability in the current context. First, we utilize a VLM to estimate $m_k$ and $n_k$ from the object category, visual observation, object mask, and high-level context from $\mathcal{M}^{\text{sem}}$. The resulting label is then projected onto the corresponding object mask to update $\mathcal{M}^{\text{act}}$.
However, the attribute generation by the VLM may be misleading without actual interaction, so after a failed attempt of the manipulation skills, the corresponding label $att_k$ is reset to $\mathsf{static}$. With more diverse manipulation skills beyond picking and pushing, INOVG can accommodate versatile interactive modes through VLMs' reasoning abilities.

\subsection{Relabel-Based Exploratory Global Policy}
\label{sec:global_policy}
Fine-grained open-vocabulary object goals pose significant challenges for LLM-based global policies, as these objects can appear at arbitrary positions beyond the LLMs' knowledge. In addition, RL-based policies with limited generalization capabilities can hardly handle open-vocabulary goals as well. 
To address this challenge, we develop a relabel-based exploratory global policy. Although LLMs have no knowledge of the exact positions of these fine-grained objects, the relationships between these objects and landmarks, such as furniture, are commonly encoded in LLMs. Therefore, the global policy first maps the goal $G$ to a landmark $G_{pre}$ in a predefined set using LLMs. As this set is fixed, the global policy towards the landmarks is trained using RL, which can also be replaced with an LLM-based policy.
In the following, we first introduce the relabeling strategy and then present the RL-based backbone policy.

Specifically, we employ GPT-5.1 to relabel the current goal $G$ to a predefined landmark $G_{pre}$. For example, as shown in Figure \ref{fig:system}, although GPT-5.1 does not know the exact position of the laptop, it knows that laptops are more likely to appear on the table, so it relabels the goal ``laptop'' to the landmark ``table''. 
The relabeling is guided by a structured prompt that encourages the model to reason over typical indoor co-location patterns, functional relationships, and synonym or variant matches, and to select a single most relevant landmark category from the fixed candidate set.

Next, we present how the global policy for the landmarks is trained. Let $\mathcal{M}^{\text{sem}}_t$ denote the open-vocabulary semantic map constructed from all detected categories at time $t$, whose channel dimension $K_t$ varies over time.
To provide a fixed-dimensional input to the global policy, we extract a landmark-centric subset $\tilde{\mathcal{M}}^{\text{sem}}_t \subseteq\mathcal{M}^{\text{sem}}_t$. The landmark-centric map $\tilde{\mathcal{M}}^{\text{sem}}_t$ contains the following channels: $m$ landmark-category layers, $n$ structural map layers, and one background layer. Let $\textit{id}$ denote the discrete landmark category of the relabeled goal $G_{pre}$. The state of the global policy is defined as
\begin{equation}
s_t = \phi\!\left(\tilde{\mathcal{M}}^{\text{sem}}_t, p_t, \textit{id}\right),
\end{equation}
where $\phi$ denotes a state representation function, which is trained end-to-end with the following policy network $\pi_{\mathrm{G}}$.
The global policy $\pi_{\mathrm{G}}$ outputs a subgoal $u_t$ in normalized top-down map coordinates:
\begin{equation}
u_t = \pi_{\mathrm{G}}(s_t) \in [0,1)^2,
\end{equation}
which is subsequently transformed into map coordinates and passed to the local policy for execution. The global policy is trained with 
PPO \cite{schulman2017proximal}. 
Note that we design a fallback mechanism for the relabeling strategy to avoid the negative effects of wrong landmarks. When the agent is in the neighborhood of the selected landmark for more than a time threshold $\tau^t$, the LLM is prompted to propose a new landmark. 
With a more comprehensive landmark set, INOVG can achieve better navigation performance towards fine-grained goals.

\begin{table*}[t]
\begin{minipage}[t]{0.35\textwidth}
\vspace{0pt}
\centering
\caption{Comparison on RoboTHOR.}
\label{tab:robothor_results}
\small
\setlength{\tabcolsep}{4pt}
\begin{tabular}{l|ccc}
\toprule
Method & Succ.(\%)$\uparrow$ & SPL(\%)$\uparrow$ & DTS(m)$\downarrow$ \\
\midrule
SemExp    & 38.8 & 21.0  & 1.3494 \\
Pixel-Nav & 25.7 & 12.75 & 2.9738 \\
VLFM      & 42.3 & 23.0  & --     \\
UniGoal   & 48.0 & 24.2  & --     \\
INOVG     & \textbf{49.8} & \textbf{24.7} & \textbf{1.3083} \\
\bottomrule
\end{tabular}
\end{minipage}\hfill
\begin{minipage}[t]{0.63\textwidth}
\vspace{0pt}
\centering
\caption{Comparison on HM3D-OVON.}
\label{tab:hm3d_ovon_result}
\small
\setlength{\tabcolsep}{4pt}
\begin{tabular}{lccc}
\toprule
\multirow{2}{*}{Method} 
& Val Seen 
& Val Seen Synonyms 
& Val Unseen \\
\cmidrule(lr){2-4}
& Succ.(\%)$\uparrow$ / SPL(\%)$\uparrow$
& Succ.(\%)$\uparrow$ / SPL(\%)$\uparrow$
& Succ.(\%)$\uparrow$ / SPL(\%)$\uparrow$ \\
\midrule
VLFM      & 35.2 / 18.6 & 32.4 / 17.3 & 35.2 / 19.6 \\
DAgRL+OD  & 38.5 / 21.1 & 39.0 / 21.4 & 37.1 / \textbf{19.9} \\
TANGO     & - / -       & - / -       & 35.5 / 19.5 \\
INOVG     & \textbf{44.2} / \textbf{24.6} & \textbf{39.8} / \textbf{21.6} & \textbf{40.2} / 18.6 \\
\bottomrule
\end{tabular}
\end{minipage}
\end{table*}

\subsection{Context-Aware Interactive Local Policy}
\label{sec:interactive_pointnav}

As the global policy specifies the subgoal $u_t$, the local policy aims to navigate to it with necessary object interaction. 
Unlike conventional navigation policies, the interactive local policy needs to balance geometric path length against interaction effort.

Crucially, $\mathcal{M}^{\text{act}}$ enables cost-aware planning over manipulatable obstacles.
Instead of removing movable objects from the occupancy map, which may introduce unsafe phantom-free space under projection noise, we assign interaction-dependent traversal costs to individual grid cells.
Specifically, we define a cost-aware map $\mathcal{C}(i,j)$, where larger values indicate higher traversal or interaction effort:
\begin{equation}
\mathcal{C}(i,j)=
\begin{cases}
+\infty, & \mathcal{M}^{\text{act}}(i,j)=\mathsf{static}, \\
c_{\mathsf{push}}, & \mathcal{M}^{\text{act}}(i,j)=\mathsf{push}, \\
c_{\mathsf{pick}}, & \mathcal{M}^{\text{act}}(i,j)=\mathsf{pick}, \\
1, & (i,j)\ \text{is free space},
\end{cases}
\label{eq:costmap}
\end{equation}
where $1 < c_{\mathsf{pick}},\, c_{\mathsf{push}} < +\infty$.
This formulation guides planning toward low-effort interaction strategies while remaining robust to perception and projection noise, since occupied regions are never naively treated as free space.

At each decision cycle, we construct the cost-aware map $\mathcal{C}$ from Eq.~\eqref{eq:costmap} and compute a cost-to-go field $T$ by solving the weighted Eikonal equation:
\begin{equation}
\left|\nabla T(i,j)\right| = \mathcal{C}(i,j).
\label{eq:eikonal}
\end{equation}

The resulting potential field $T$ serves as a cost-to-go function over the workspace, encoding the cumulative traversal cost under the current context-aware interaction map.
At each timestep, the planner performs local waypoint selection within a short horizon ($0.25$m) by choosing the neighbor with minimal $T$, and then issues a low-level control action to track this waypoint.
This realizes a receding-horizon, gradient-following navigation policy that descends the cost-to-go surface while accounting for interaction-induced costs.

After the agent executes the action, the perception module updates $\mathcal{M}^{\text{sem}}$ and $\mathcal{M}^{\text{act}}$ using newly acquired observations. 
To reduce the time delay, only the frontier elements of $\mathcal{M}^{\text{act}}$ are updated. 
The global policy then selects the next subgoal based on the updated maps, forming a closed loop that progressively refines belief and advances toward the target. When the target is detected, the global subgoal is replaced by the projected target region in $\mathcal{M}^{\text{sem}}$, and the episode terminates once the agent reaches the target proximity and issues \texttt{STOP}.

\subsection{Implementation Details and Runtime}
\label{sec:implementation}

\textbf{Implementation Details.}
In all experiments, we set $c_{\mathsf{pick}}=10$ and $c_{\mathsf{push}}=20$ in Eq.~\eqref{eq:costmap}, with unit free-space cost and non-traversable static obstacles.
The backbone global policy is trained on HM3D-OVON using PPO, with the identical network architecture, reward formulation, and optimization hyperparameters of SemExp~\cite{chaplot2020object}, and is frozen during evaluation.
Training and evaluation use the same fixed set of $15$ landmarks: \textit{sofa, tv, bed, wardrobe, toilet, bathtub, sink, oven, refrigerator, table, bookshelf, chair, cabinet, stove}, and \textit{window}, without scene-specific tuning.

\textbf{Runtime.}
Training and evaluation are conducted on an Intel i7-14700KF workstation with $64$\,GB of memory and one NVIDIA RTX 4080 Super GPU.
With GPT-5.1 and $160\times120$ input images, the INOVG framework has an average decision latency of $1.2\,\mathrm{s}$ per step.

\section{Simulation Experiments}

We evaluate INOVG in simulated obstacle-free and obstacle-blocked open-vocabulary navigation. We describe the settings, compare state-of-the-art methods, and ablate each component, with qualitative examples.

\textbf{Simulation settings.}
The simulated LoCoBot has a radius of $0.18\,\mathrm{m}$ and a camera height of $0.88\,\mathrm{m}$, with $160\times120$ input images and a horizontal field of view of $79.0^\circ$.
Skill-level actions are forward motion by $0.25\,\mathrm{m}$, left/right turns by $30^\circ$, push, pick, and stop.
Episodes allow at most $500$ navigation steps for standard open-vocabulary navigation and $200$ for interaction-focused, obstacle-rich settings.
The success distance threshold is $d_s=1.0\,\mathrm{m}$.

\subsection{Open-Vocabulary Navigation Experiments}
\label{no_obs}

\begin{figure}[t]
    \centering
    \includegraphics[width=\linewidth]{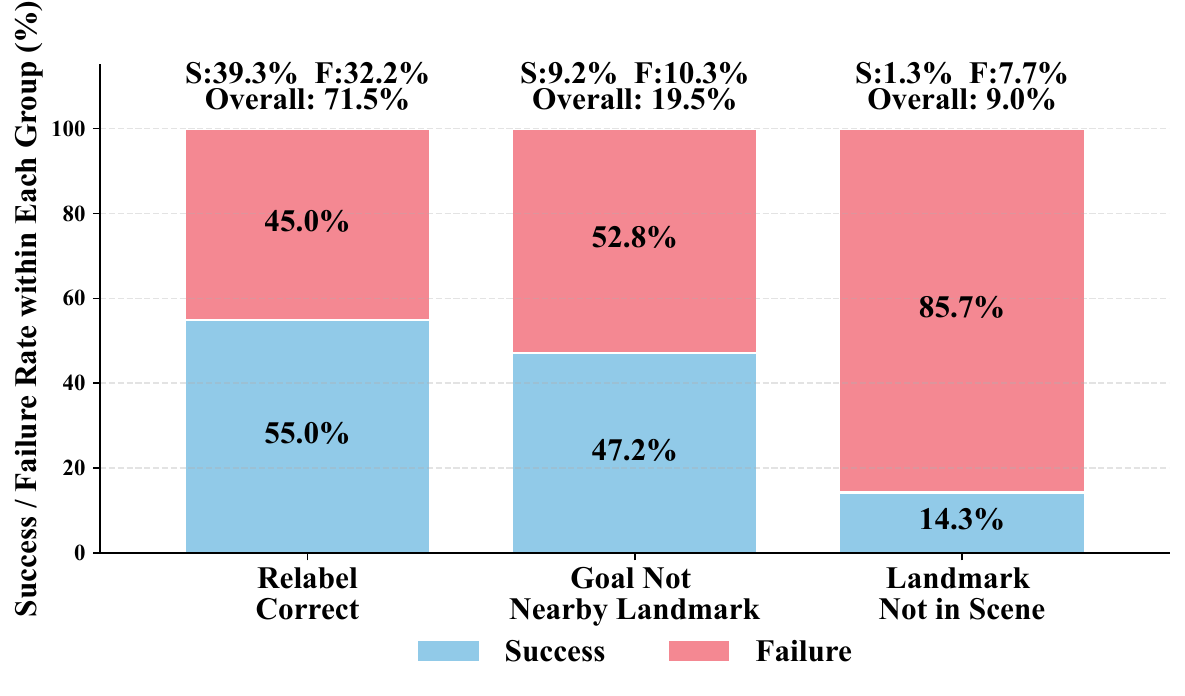}
    \caption{Success and failure rates under different landmark relabeling conditions.}
    \label{fig:failure_grouped_stacked_bar}
\end{figure}

\textbf{Datasets.} We evaluate on RoboTHOR and HM3D-OVON. RoboTHOR, our primary benchmark for standard open-vocabulary ObjectNav, is an AI2-THOR-based indoor simulator with realistic household scenes, object annotations, and physics-enabled interaction. HM3D-OVON is a large-scale open-vocabulary ObjectNav benchmark with over 15K annotated household object instances from 379 categories in HM3D scenes. We use it to test generalization to diverse language-specified object goals in photo-realistic indoor environments.

\textbf{Baselines.} We compare closed-set and open-vocabulary methods. \textbf{SemExp}~\cite{chaplot2020object} uses closed-set semantic maps for navigation. We retrain its perception on RoboTHOR to reduce the domain gap, retaining its planning and exploration. \textbf{UniGoal}~\cite{yin2025unigoal} constructs scene and goal graphs for LLM-based matching in universal zero-shot goal-oriented navigation. \textbf{Pixel-Nav}~\cite{cai2024bridging} learns to select goal-relevant pixels as intermediate navigation targets. \textbf{VLFM}~\cite{yokoyama2024vlfm} uses a pre-trained VLM to select semantically promising frontiers for zero-shot ObjectNav. \textbf{DAgRL+OD}~\cite{yokoyama2024hm3d} combines DAgger- and RL-trained exploration with an open-vocabulary detector and a point-goal policy for direct navigation to detected targets. \textbf{TANGO}~\cite{ziliotto2025tango} uses an LLM to compose executable primitive programs for training-free embodied navigation.

\begin{table*}[t]
\centering
\begin{minipage}[t]{0.48\textwidth}
\vspace{0pt}
\centering
\caption{Ablation results under obstacle and obstacle-free settings.}
\label{tab:robothor_obstacles_ablation}
\footnotesize
\setlength{\tabcolsep}{2.5pt}
\renewcommand{\arraystretch}{1.05}
\begin{tabular}{cccccc}
\toprule
Setting & Method & Succ.(\%)$\uparrow$ & SPL(\%)$\uparrow$ & DTS(m)$\downarrow$ & STS (\%)$\uparrow$\\
\midrule 
\multirow{5}{*}{w/ obs} 
& OVNav+ADIN & 36.0 & 26.20 & 2.191 & 6.2 \\
& INOVG w/o $\mathcal{M}_{\mathrm{act}}$ & 24.0 & 18.58 & 2.4999 & 1.8 \\
& INOVG w/o $n_k$ & 42.0 & 29.86 & 0.9381 &  9.5\\
& INOVG w/o $m_k$ & 49.0 & 32.58 & 0.9005 & 11.3 \\
& INOVG & \textbf{55.0} & \textbf{38.25} & \textbf{0.8509} & \textbf{13.7} \\
\midrule 
w/o obs & INOVG & 58.0 & 42.52 & 0.7474 & -\\
\bottomrule
\end{tabular}
\par\vspace{0.8\baselineskip}
\caption{Real-world experimental results.}
\label{tab:real_world_results}
\small
\setlength{\tabcolsep}{3pt}
\renewcommand{\arraystretch}{1.05}
\begin{tabular}{lcccc}
\toprule
Method & Succ.$\uparrow$  & SPL(\%)$\uparrow$  & DTS(m)$\downarrow$ & Succ. w/o EF$\uparrow$\\
\midrule
OVNav+ADIN & 3/10 & 23.23 & 1.79 & 3/6\\
INOVG & \textbf{8/10} & \textbf{59.79} & \textbf{0.35} & \textbf{8/8}\\
\bottomrule
\end{tabular}
\par\vspace{2pt}
{\footnotesize\raggedright
\textit{Note.} Succ. w/o EF denotes the success rate after excluding episodes in which interactive action execution failed.\par}
\end{minipage}\hfill
\begin{minipage}[t]{0.48\textwidth}
\vspace{0pt}
\centering
\makeatletter
\def\@captype{figure}
\makeatother
\includegraphics[width=\linewidth]{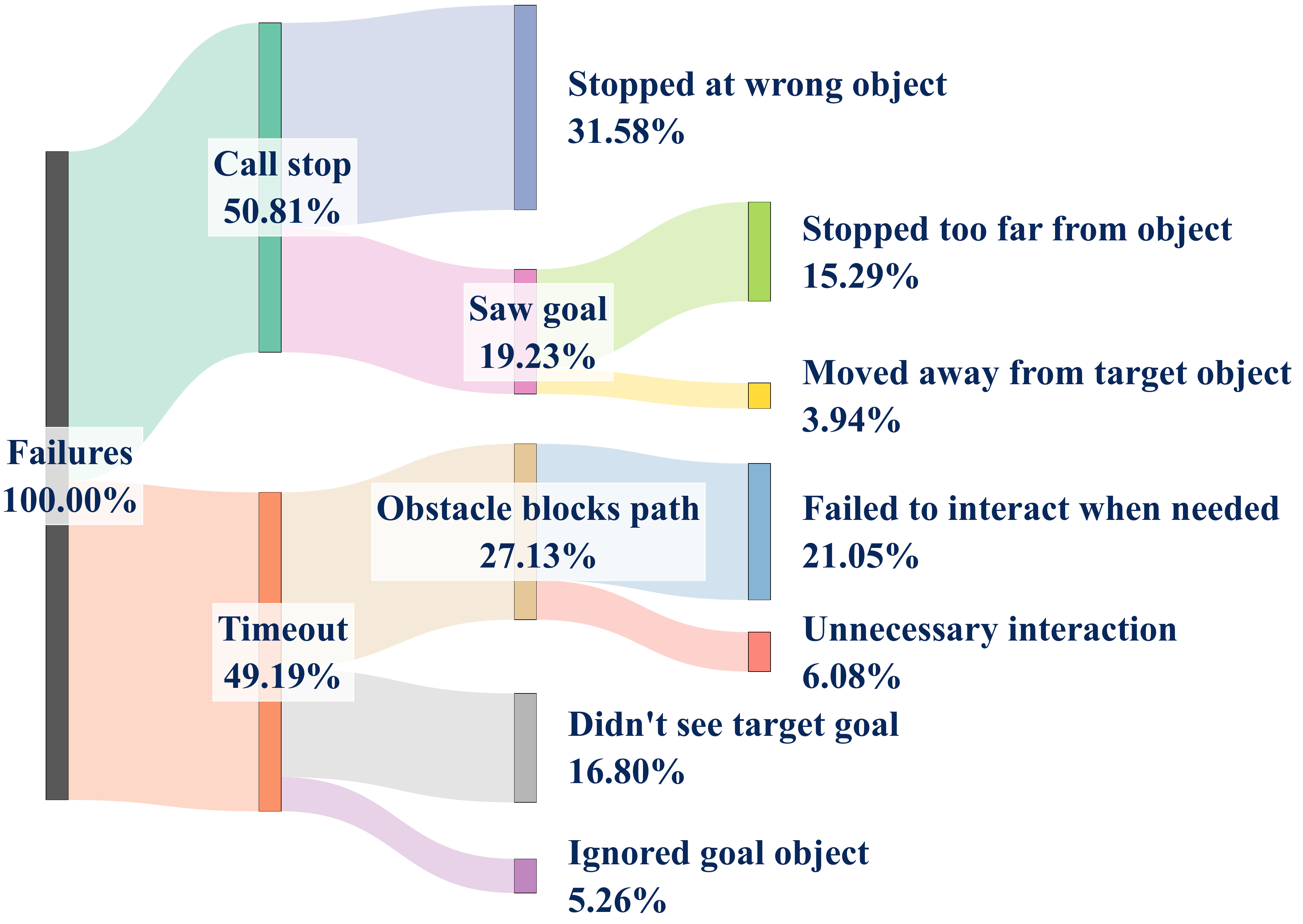}
\caption{\textbf{Failure analysis in interactive open-vocabulary ObjectNav.}
Failed episodes in cluttered obstacle-blocked settings are categorized into call-stop and timeout errors with fine-grained causes.}
\label{fig:failure_sankey_reason}
\end{minipage}
\par\vspace{0.8\baselineskip}
\centering
\caption{Performance comparison under different obstacle settings.}
\label{tab:obstacle_num_settings}
\footnotesize
\setlength{\tabcolsep}{4pt}
\renewcommand{\arraystretch}{1.05}
\resizebox{\textwidth}{!}{
\begin{tabular}{lccccccccc}
\toprule
\multirow{2}{*}{Method} 
& \multicolumn{3}{c}{1 obstacle on keypoint} 
& \multicolumn{3}{c}{random 5 obstacles} 
& \multicolumn{3}{c}{random 10 obstacles} \\
\cmidrule(lr){2-4}
\cmidrule(lr){5-7}
\cmidrule(lr){8-10}
& Success(\%)$\uparrow$ & SPL(\%)$\uparrow$ & DTS(m)$\downarrow$
& Success(\%)$\uparrow$ & SPL(\%)$\uparrow$ & DTS(m)$\downarrow$
& Success(\%)$\uparrow$ & SPL(\%)$\uparrow$ & DTS(m)$\downarrow$ \\
\midrule
INOVG w/o $\mathcal{M}_{\mathrm{act}}$
& 24.0 & 18.58 & 2.4999 
& 28.0 & 19.07 & 1.9716 
& 23.0 & 14.3  & 2.3721 \\
INOVG 
& \textbf{55.0} & \textbf{38.25} & \textbf{0.8509} 
& \textbf{50.0} & \textbf{30.04} & \textbf{0.9263} 
& \textbf{48.0} & \textbf{31.8}  & \textbf{1.1699} \\
\bottomrule
\end{tabular}
}
\end{table*}

\textbf{Results and Analysis.}
On obstacle-free RoboTHOR (Table~\ref{tab:robothor_results}), INOVG performs best overall: 49.8\% Success, 24.7\% SPL, and 1.3083\,m DTS.
It clearly outperforms SemExp and Pixel-Nav, and slightly exceeds UniGoal in Success and SPL.
The relabel-based global policy is thus competitive in standard open-vocabulary ObjectNav, although the full framework mainly targets cluttered scenes requiring interaction.

Against more recent baselines on HM3D-OVON (Table~\ref{tab:hm3d_ovon_result}), INOVG achieves the best Success and SPL on Val Seen and Val Seen Synonyms, and the highest Success on Val Unseen.
This shows strong generalization to seen and unseen open-vocabulary goals.
DAgRL+OD uses large-scale demonstrations and task-specific policy training; VLFM and TANGO use VLM-based frontier scoring or LLM-composed primitives.
INOVG instead uses landmark relabeling to reduce fine-grained goal ambiguity, improving open-vocabulary navigation robustness.

We further analyze landmark relabeling (Fig.~\ref{fig:failure_grouped_stacked_bar}).
The module selects a correct nearby functional landmark in 71.5\% of episodes.
With correct relabeling, navigation success reaches 55.0\%, showing that functional landmarks effectively guide fine-grained object search.
Even with incorrect relabeling, some episodes succeed: the landmark is only a search prior, and exploration continues until target detection.
When the selected landmark is absent, success drops to 14.3\%, making missing landmarks the most harmful relabeling failure mode.

\subsection{Obstacle-Blocked Navigation Experiments}
\label{obs}

\textbf{Datasets.}
We construct $100$ obstacle-blocked scenarios with movable furniture at geometrically critical locations along the shortest path to the goal. These test whether interaction can restore reachability. We also test two natural clutter settings with $5$ or $10$ movable obstacles randomly placed in open spaces in the same scenes. The latter adds denser clutter and more realistic structural occlusions.

\textbf{Baselines and Ablations.}
\textbf{OVNav+ADIN}, our decoupled baseline, combines our open-vocabulary perception and global policy with ADIN~\cite{wang2024interactive}, a point-goal interaction-aware navigation method for restoring reachability.
We evaluate three INOVG ablations:
\textbf{w/o $\mathcal{M}^{\text{act}}$}, which removes the context-aware interaction map;
\textbf{w/o $m_k$}, which removes intrinsic manipulability reasoning;
and \textbf{w/o $n_k$}, which removes interaction-necessity reasoning.
Beyond Success, SPL, and DTS, we measure operational efficiency using ADIN's~\cite{wang2024interactive} Success weighted by Time Steps (STS), with timesteps adapted to our skill-level actions:
\begin{equation}
\mathrm{STS}=\frac{1}{N}\sum_{n=1}^{N}\mathrm{Suc}_n\frac{L_n/\mathrm{grid}}{T_n},
\label{eq:sts}
\end{equation}
where $N$ counts evaluation episodes, $\mathrm{Suc}_n\in\{0,1\}$ indicates success in episode $n$, $L_n$ is its shortest-path length, and $\mathrm{grid}$ is the distance of one forward action.
The effective timestep cost is
\begin{equation}
T_n=N_{\mathrm{move}}+N_{\mathrm{turn}}+t_{\mathrm{push}}N_{\mathrm{push}}+t_{\mathrm{pick}}N_{\mathrm{pick}},
\label{eq:sts_time}
\end{equation}
where $N_{\mathrm{move}}$, $N_{\mathrm{turn}}$, $N_{\mathrm{push}}$, and $N_{\mathrm{pick}}$ count each skill's executions in episode $n$.
Movement and turning have unit cost; $t_{\mathrm{pick}}=2$ and $t_{\mathrm{push}}=4$ reflect the longer push duration.
All methods use these weights; higher STS means better success-weighted operational efficiency.

\begin{figure*}[t]
\centering
\includegraphics[width=\textwidth]{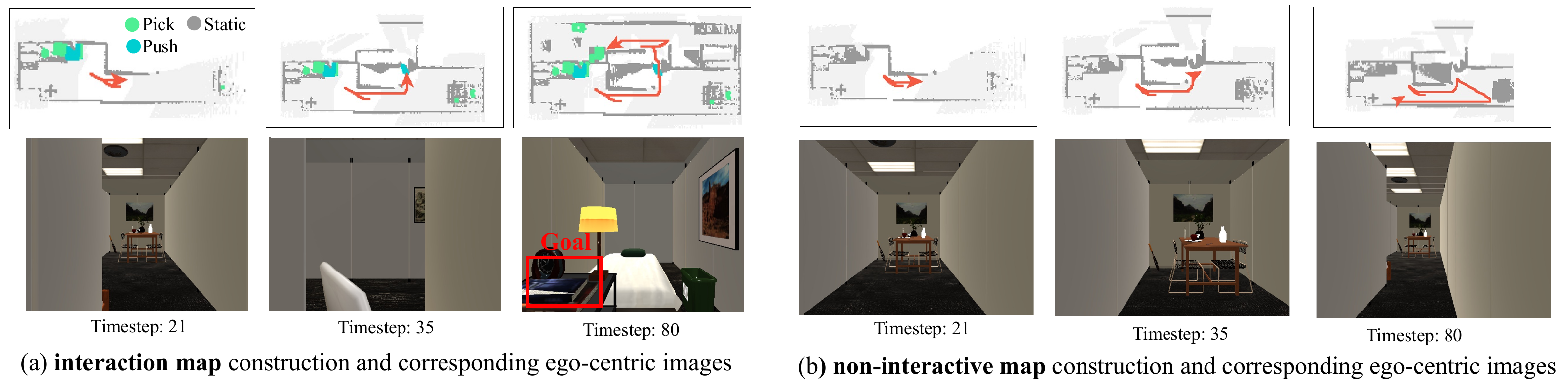}
\caption{Example navigation trajectories comparing with the interaction map (subfigure a) and without the interaction map (subfigure b). The goal for this task is \textit{book}, and the red curves in the maps in the upper row denote trajectories with arrows indicating headings.}
\label{fig:simulator_obstacle}
\par\vspace{0.8\baselineskip}
\includegraphics[width=\textwidth]{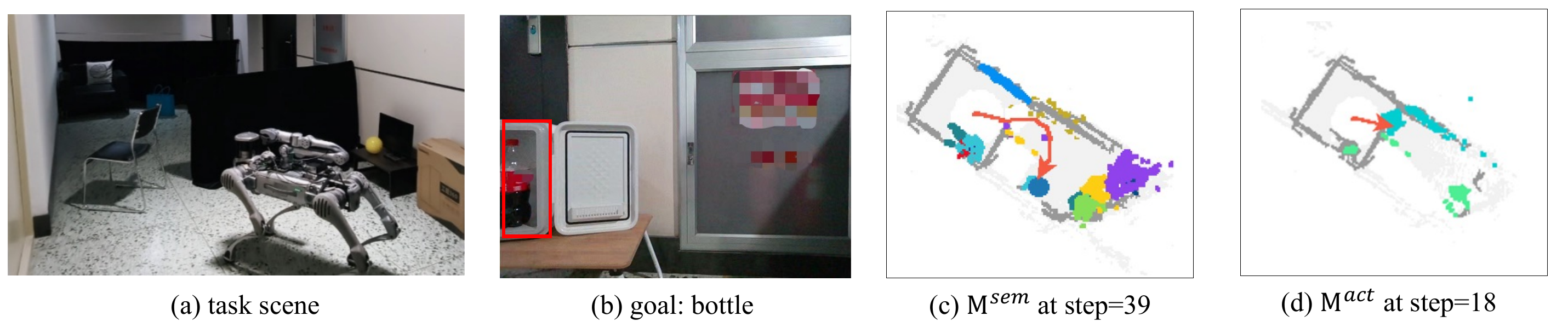}
\caption{Real-world open-vocabulary interactive navigation example.
The path to the goal is initially blocked by a chair. The interaction map labels the chair as \textit{pushable} (blue color in subfigure d), and after interaction, the navigation finally succeeds.}
\label{fig:real}
\end{figure*}

\textbf{Results and Analysis.} INOVG performs best in the obstacle-blocked setting (Table~\ref{tab:robothor_obstacles_ablation}): $55.0\%$ Success, $38.25\%$ SPL, and $0.8509$\,m DTS.
It exceeds OVNav+ADIN by $19.0\%$ Success and $12.05\%$ SPL, showing that simply combining open-vocabulary navigation with point-goal interaction is insufficient.
With the same action-time weights, INOVG achieves $2.21\times$ OVNav+ADIN's STS, demonstrating substantially better success-weighted operational efficiency.
The ablations identify $\mathcal{M}^{\mathrm{act}}$ as the most critical component.
Removing it lowers Success from $55.0\%$ to $24.0\%$ and significantly reduces SPL.
Removing $m_k$ or $n_k$ also reduces performance: both intrinsic manipulability and interaction necessity are needed for reliable path restoration.
The small gap between obstacle-blocked and obstacle-free results further suggests that selective interaction effectively restores reachability.
Figure~\ref{fig:simulator_obstacle} compares INOVG with and without $\mathcal{M}^{\text{act}}$. With the map, the agent can identify and remove the blocking object before proceeding toward the target. Without it, the agent tends to stop before the obstacle.

Table~\ref{tab:obstacle_num_settings} compares obstacle densities.
Despite denser clutter making navigation harder, INOVG remains robust across critical-path blockage and random $5$- and $10$-obstacle settings.
Thus, its interaction reasoning generalizes from deliberately blocked paths to more naturally distributed clutter.

\textbf{Failure Analysis.}
We analyze failures in Table~\ref{tab:obstacle_num_settings} across all three obstacle settings.
Failures mainly comprise call-stop and timeout errors (Fig.~\ref{fig:failure_sankey_reason}). Most call-stop errors arise from stopping at a wrong object, indicating persistent perception and goal-grounding challenges for open-vocabulary targets. Most timeouts occur when the agent fails to interact with blocking obstacles as needed. Better perception robustness and interaction estimation could reduce these failures.

\section{Real-World Experiments}

We deploy INOVG on a Unitree B2 quadruped robot with a Unitree Z1 lightweight arm for mobile manipulation. 
We test in 10 unseen scenes, each with two adjacent rooms linked by a narrow passage and movable obstacles (e.g., a chair or bag) partially blocking the direct route to the target. Each episode specifies an open-vocabulary object goal (e.g., \emph{box}, \emph{bottle}, \emph{ball}). Success requires reaching it through end-to-end navigation and any necessary interactions. INOVG achieves 80\% Success (59.79\% SPL, 0.35\,m DTS), substantially exceeding OVNav+ADIN's 30\% Success (Table~\ref{tab:real_world_results}).
As in simulation, the robot clears manipulatable obstacles detected by $\mathcal{M}^{\text{act}}$ to create a feasible path (Fig.~\ref{fig:real}).
Remaining failures mainly stem from low-level interaction execution on deformable or poorly constrained obstacles (e.g., bags), rather than goal grounding or high-level planning.

\section{Conclusion}
In this work, we presented INOVG, an interactive navigation framework for open-vocabulary object goals in cluttered indoor environments. INOVG combines a relabel-based exploratory global policy with a context-aware interactive local policy, enabling the agent to use functional landmarks for open-vocabulary exploration and selectively interact with obstacles to restore path reachability. Experiments on RoboTHOR and HM3D-OVON demonstrate that INOVG improves open-vocabulary ObjectNav performance in standard navigation settings, while obstacle-blocked experiments and ablations show the importance of the context-aware interaction map for effective and non-redundant interaction. Real-world deployment on a mobile manipulation platform further validates the practicality of our framework under sensing and mapping noise. 
However, the limitations of INOVG include a relatively small set of interaction skills, so potential future work can extend INOVG to richer interaction skills, e.g., manipulating articulated objects and learned manipulation policies.

\bibliographystyle{IEEEtran}
\bibliography{references}

\end{document}